\documentclass[letterpaper]{article}
\usepackage{aaai2027}
\usepackage[hyphens]{url}
\usepackage{graphicx}
\usepackage{natbib}
\usepackage{caption}
\usepackage{amsmath,amssymb}
\usepackage{booktabs,multirow,threeparttable}
\usepackage{adjustbox}
\usepackage[table]{xcolor}
\definecolor{oursrow}{RGB}{246,246,246}
\newcommand{\NA}{--}
\newcommand{\OursCell}[1]{\cellcolor{oursrow}{#1}}
\newcommand{\ONA}{\OursCell{\NA}}

\title{Not All Source Data Transfer Equally: In-Run Target-Conditioned Source Data Valuation and Reweighting for UDA Person Re-Identification}
\author{
    Yujia Zhang\textsuperscript{\rm 1},
    Yongfei Zhang\textsuperscript{\rm 1,2}\thanks{Yongfei Zhang is the corresponding author\newline (e-mail: yfzhang@buaa.edu.cn).},
    Changxiao Ma\textsuperscript{\rm 1},\\
    Yuzhuo Ma\textsuperscript{\rm 1},
    Haoxuan Xu\textsuperscript{\rm 1},
    Hangyuan Yang\textsuperscript{\rm 1}
}
\affiliations{
    \textsuperscript{\rm 1}School of Computer Science and Engineering, Beihang University, Beijing, China\\
    \textsuperscript{\rm 2}State Key Laboratory of Virtual Reality Technology and Systems, Beihang University, Beijing, China\\
    \{yujia\_zhang, yfzhang, cxma124, mayuzhuo, xhaoxuan, hyyang\}@buaa.edu.cn
}

\begin{document}

\maketitle

\begin{abstract}
Unsupervised domain adaptive person re-identification (UDA ReID) is commonly framed as target pseudo-label refinement. Yet target clusters are initialized and repeatedly reshaped by labeled source supervision. We argue that source utility is neither intrinsic nor static: a source unit can be discriminative in its home domain while inducing misleading cross-camera neighborhoods or unstable associations in the target domain, and its effect may change as adaptation progresses. Existing methods nevertheless treat source data as a fixed and uniformly beneficial resource, overlooking both target-conditioned and temporal mismatches.
We propose Dual-Utility Source Valuation (DUSV), an in-run framework that advances source data optimization along three dimensions: from source-only to joint source-target utility, from identity-level to camera-aware identity-camera units, and from static scoring to checkpoint-local estimation. DUSV formulates Source Discriminative Energy (SDE) and Target Structural Energy (TSE) to characterize source reliability and evolving target structure, respectively. In-Run Structural Response Estimation (ISRE) estimates these effects along one valuation trajectory. Promote-Retain-Suppress (PRS) converts recent responses into source replay weights. A fresh adaptation run applies these weights and routes them to target pseudo-clusters.
Across UDA ReID hosts, gains over the corresponding host reach 4.0 mAP and 5.7 Rank-1 points. On Market-1501$\rightarrow$MSMT17 with TransReID, DUSV gains 0.66 mAP and 0.99 Rank-1 points over KAIROS.

\end{abstract}

\begin{figure}[t]
    \centering
    \includegraphics[width=0.98\linewidth]{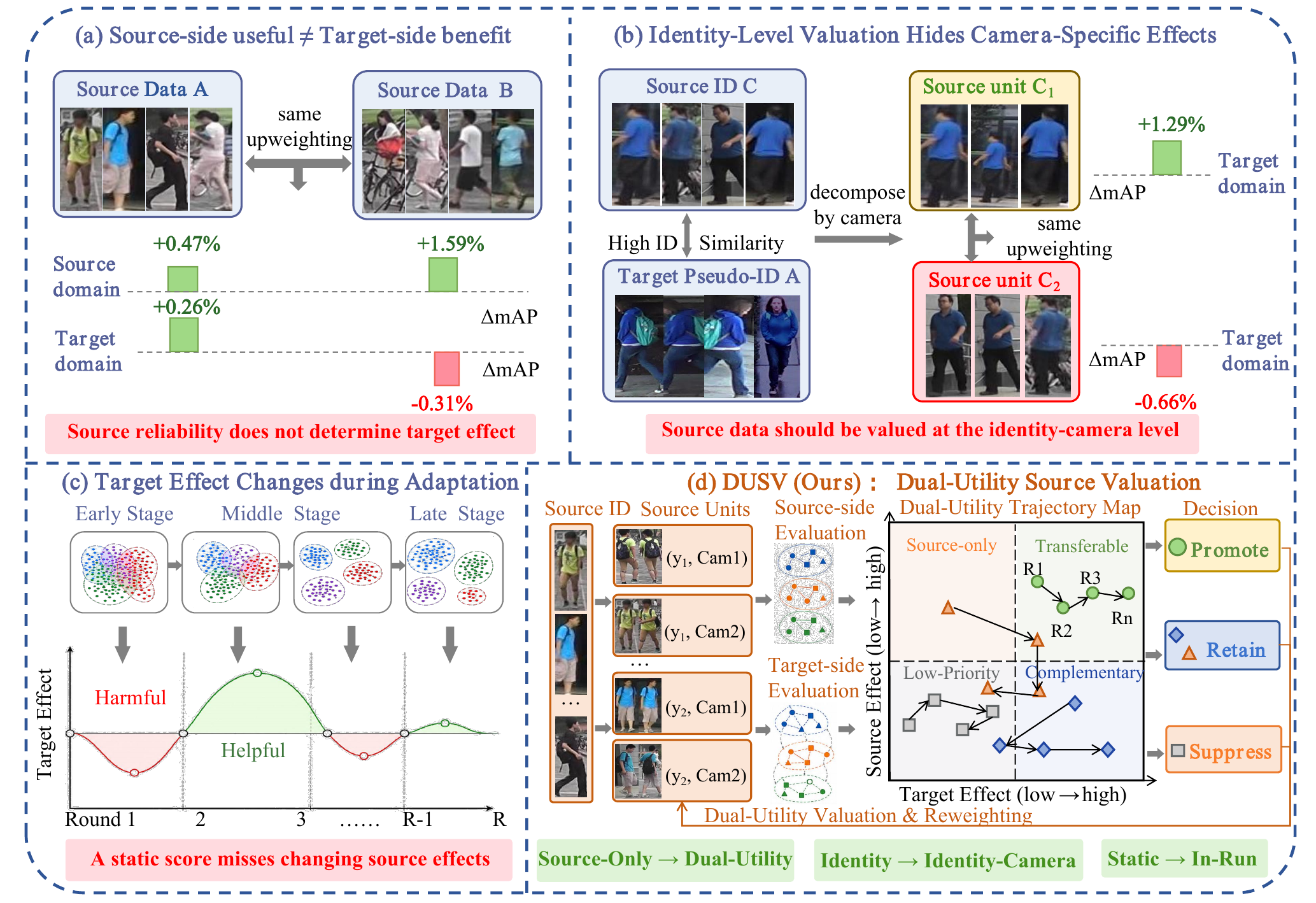}
   \caption{
Motivation and overview of DUSV.
(a) Source reliability and target benefit can diverge.
(b) Identity-level valuation obscures camera-specific effects.
(c) Target effects evolve across adaptation rounds.
(d) DUSV combines dual-utility, identity-camera, and in-run valuation.
}
    \label{fig:motivation}
\end{figure}

\section{Introduction}

Person re-identification (ReID) is a core cross-camera retrieval task in
multimedia understanding. UDA ReID transfers supervision from a labeled source
domain to an unlabeled target camera network through source-supervised
initialization, target clustering, and pseudo-label self-training. Existing
methods mainly refine target supervision via neighborhood modeling
~\cite{Zhong_2019_CVPR}, memory-based contrastive learning
~\cite{Ge_2020_ICLR,Dai_2022_ACCV}, or camera-aware pseudo-label correction
~\cite{Lee_2023_ICCV}. Yet the target structure is initialized by source
supervision: unsuitable source patterns can distort early neighborhoods, while
subsequent clustering and self-training may amplify these errors. Selective
source reuse therefore provides a direct means to control error propagation.

A fundamental challenge in source data valuation is that usefulness in the source domain does not necessarily translate into benefit in the target domain. A source unit may be clean and discriminative for source training while introducing camera- or scene-specific shortcuts into the target neighborhood graph. As illustrated in Fig.~\ref{fig:motivation}(a), transfer value is not an intrinsic property of source data. It depends on the target domain, and the same source unit may help adaptation to one target domain while harming another. Source valuation for UDA ReID should therefore account for both source discrimination and target-specific structural effects.

Recent source-aware methods use source knowledge to support target adaptation, but they often model source data at a coarse granularity. Source-guided pseudo-labeling~\cite{Dubourvieux_2020_SGPL}, similarity-preserving transfer~\cite{Rami_2024_WACV}, and expert-based adaptation~\cite{Nehdi_2026_WACV} improve target clustering using source information, but typically operate at the domain, expert, or identity level. Fig.~\ref{fig:motivation}(b) illustrates the limitation of identity-level modeling: camera subsets belonging to the same source identity may have opposite effects on the target structure. A finer identity-camera granularity is therefore needed to retain identity supervision while revealing camera-dependent bias.

Transfer utility evolves during adaptation: as target neighborhoods and
pseudo identities are updated, an initially beneficial source unit may later
become harmful, as illustrated in Fig.~\ref{fig:motivation}(c). General data
valuation methods estimate sample utility through influence functions,
meta-reweighting, or Shapley-style contributions~\cite{Koh_2017_ICML,
Ren_2018_ICML,Ghorbani_2019_ICML,Wang_2025_ICLR}, but typically rely on a
clean labeled validation loss. Such supervision is unavailable in UDA ReID,
where the target domain is unlabeled and its identities are disjoint from the
source. Source utility must be inferred from its evolving effects on
target neighborhoods, cross-camera connectivity, and pseudo-cluster structure.
Static, final-checkpoint, or retraining-based valuation cannot track these effects. This motivates TSE as an unlabeled structural observer and in-run estimation of checkpoint-local transfer utility.

To address these challenges, we propose Dual-Utility Source Valuation (DUSV), summarized in Fig. 1(d). DUSV advances source assessment along three complementary dimensions: (1) Dual Source-Target Utility: Source Discriminative Energy (SDE) evaluates source reliability, while Target Structural Energy (TSE) measures target pseudo-cluster quality; (2) Identity-Camera Granularity: valuation is conducted over fine-grained identity-camera units; and (3) In-Run Estimation: In-Run Structural Response Estimation (ISRE) efficiently tracks checkpoint-local responses without deletion-based retraining. Finally, a finite-window Promote-Retain-Suppress (PRS) mechanism converts recent utility trajectories into calibrated weights for source replay and target pseudo-clusters. Extensive experiments on Market-1501, MSMT17, and CUHK03 show that DUSV consistently boosts diverse UDA ReID baselines by up to 4.0 mAP and 5.7 Rank-1 points, outperforming state-of-the-art data valuation and reweighting baselines.

Our contributions are summarized as follows:
\begin{itemize}

\item Target-Conditioned Valuation Formulation: We reveal that source-data quality in UDA ReID is target-conditioned, camera-sensitive, and temporally dynamic, and mathematically formulate it as a dynamic valuation problem over identity-camera source units.

\item Dual-Utility In-Run Framework: We propose DUSV, introducing SDE and TSE observers to capture held-out source discrimination and target pseudo-structural quality, respectively, alongside an efficient ISRE algorithm to track responses without model retraining.

\item Trajectory-Guided Adaptation: We design a finite-window Promote-Retain-Suppress (PRS) mechanism that converts dynamic utility trajectories into source replay weights and prototype-routed target pseudo-cluster weights.  

\item Extensive Empirical Validation: Experiments across Market-1501, MSMT17, and CUHK03 demonstrate that DUSV consistently boosts diverse UDA ReID baselines by up to 4.0 mAP and 5.7 Rank-1 points, supported by explicit leave-one-unit-out intervention analysis. 

\end{itemize}

\begin{figure*}[t]
\centering
\includegraphics[width=0.96\textwidth]{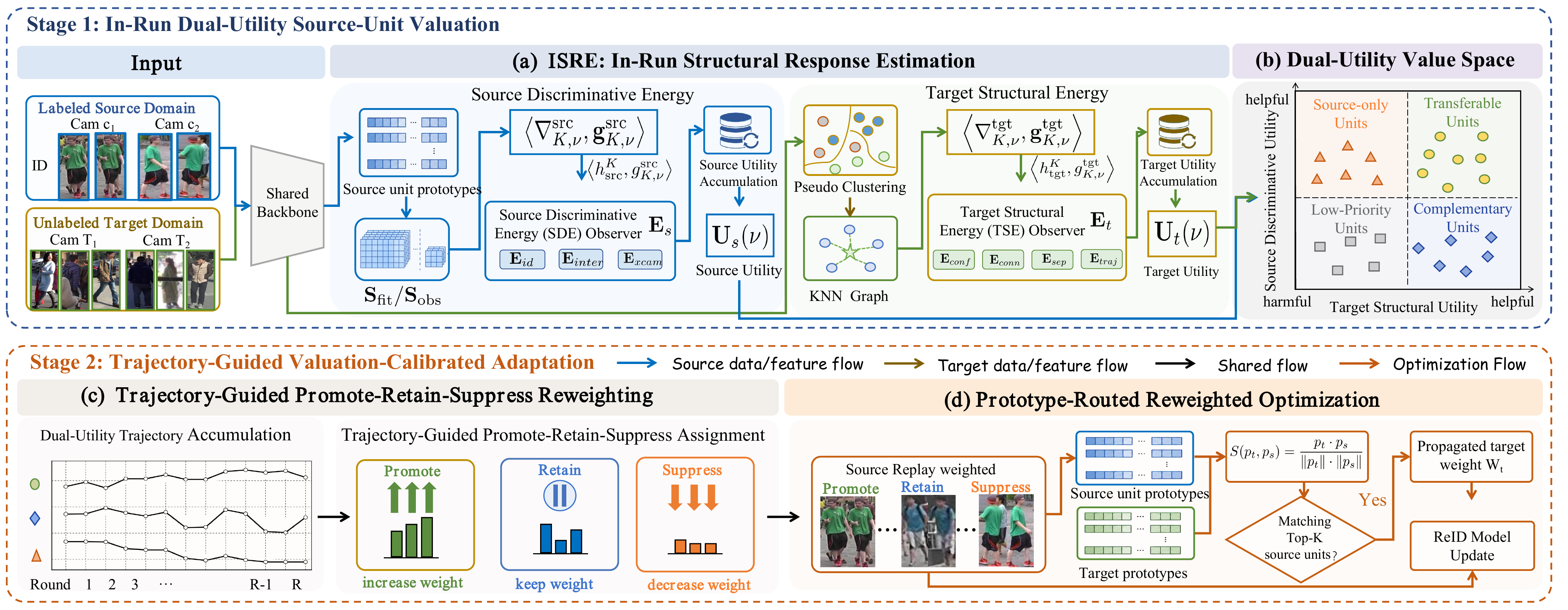}
\caption{
Overview of DUSV framework.
Stage~1 performs in-run dual-utility valuation over identity-camera source units:
(a) ISRE pairs each source-unit gradient with the SDE or TSE observer gradient
at source-pretraining and target-adaptation checkpoints, and
(b) accumulates the responses in a source--target dual-utility value space.
Stage~2 performs trajectory-guided valuation-calibrated adaptation:
(c) recent utilities determine Promote, Retain, or Suppress weights, and
(d) prototype routing transfers source-unit weights to target pseudo-clusters
for a second reweighted pass using the original host objective.
}
\label{fig:overview}
\end{figure*}

\section{Related Work}

\subsection{UDA Person Re-Identification}

UDA ReID typically begins with a model trained under labeled source supervision and then adapts it to the target domain by iteratively updating pseudo identities. Most existing methods focus on improving target-side learning through clustering and neighborhood consistency~\cite{Lin_2019_AAAI,Zhong_2019_CVPR,Fu_2019_ICCV}, mutual teaching or memory-based contrastive learning~\cite{Ge_2020_ICLR,Dai_2022_ACCV}, and camera-aware pseudo-label correction~\cite{Lee_2023_ICCV,Li_2024_CALR}.
View-aware ReID uses pose cues and a view-adaptive triplet loss to distinguish similar-looking pedestrians facing the same direction~\cite{Yang_2025_ViewAware}. More recent source-aware methods preserve source knowledge through multiple experts~\cite{Zhai_2020_MEBNet}, source-guided pseudo-labeling~\cite{Dubourvieux_2020_SGPL}, or similarity-preserving transfer~\cite{Rami_2024_WACV}. In exemplar-free lifelong ReID, historical identity prototypes are weighted by reliability and boundary risk to guide relational distillation~\cite{Yang_2026_PrototypeTransfer}. In UDA, camera subsets of the same source identity can reinforce or disrupt target neighborhoods as adaptation proceeds. DUSV tracks these effects for each identity-camera unit alongside its source reliability.

\subsection{Data Quality Assessment and Data Valuation}

Data quality assessment describes the intrinsic properties and task relevance of data, whereas data valuation estimates how individual samples or subsets contribute to model training. Representative approaches include influence estimation~\cite{Koh_2017_ICML}, meta-reweighting~\cite{Ren_2018_ICML,Shu_2019_NeurIPS}, Data Shapley~\cite{Ghorbani_2019_ICML}, training-dynamics analysis~\cite{Swayamdipta_2020_EMNLP}, and scalable proxy-based or single-run variants~\cite{Coleman_2020_ICLR,Killamsetty_2021_AAAI,SAVA_2024,Wang_2025_ICLR}. 
Applying existing valuation methods to UDA ReID faces three obstacles: the
absence of a clean labeled target validation loss, the failure of fixed scores
to capture evolving transfer utility, and the prohibitive cost of deletion- or
Shapley-based retraining. Source-only valuation also misses target effects,
whereas target-confidence scoring does not value the source units shaping target
structure. DUSV addresses these issues with SDE/TSE and ISRE-based checkpoint-local estimation in a single training run.

\section{Method}
\label{sec:method}

As illustrated in Fig.~\ref{fig:overview}, DUSV follows a two-stage
valuation-to-adaptation protocol. Stage~1 accumulates checkpoint-local dual
utilities of identity-camera units along a single training trajectory. To avoid
noisy online-weight feedback on this trajectory, Stage~2 restarts from
$\theta_s$ and applies the fixed weights in a fresh adaptation pass.
Let $\mathcal{S}=\{(x_i^s,y_i^s,c_i^s)\}_{i=1}^{N_s}$ and
$\mathcal{T}=\{(x_j^t,c_j^t)\}_{j=1}^{N_t}$ be the labeled source and
unlabeled target domains, where $y_i^s$ and $c_i^s,c_j^t$ are source identity
and camera labels. Write the model as
$\theta=(\psi,\varphi)$, with backbone $\psi$ and embedding head $\varphi$.

\subsection{In-Run Dual-Utility Source-Unit Valuation}
\label{sec:dual_utility}

We split source identities into disjoint fitting and observer sets,
$\mathcal Y^{s}=\mathcal Y^{\mathrm{fit}}\cup\mathcal Y^{\mathrm{obs}}$,
with $\mathcal Y^{\mathrm{fit}}\cap\mathcal Y^{\mathrm{obs}}=\emptyset$.
The fitting set is divided into identity-camera source units
\begin{equation}
\mathcal V
=
\left\{
\nu=(y,c):
|\mathcal S_{y,c}^{\mathrm{fit}}|>0
\right\},
\end{equation}

\paragraph{Structural observers.}
SDE and TSE are differentiable observers of held-out source structure on
$\mathcal S^{\mathrm{obs}}$ and evolving target structure, respectively.

Using $\operatorname{norm}(v)=v/(\|v\|_2+\varepsilon_0)$, set
$z_i^s=\operatorname{norm}(f_\theta(x_i^s))$,
$\mu_y^s=\operatorname{norm}(\sum_{i\in\mathcal I_y^{\mathrm{obs}}}z_i^s)$,
and $p_{y,c}^{\mathrm{obs}}=\operatorname{norm}
(\sum_{i\in\mathcal I_{y,c}^{\mathrm{obs}}}z_i^s)$.
Here $\mathcal I^{\mathrm{obs}}$ indexes all observer images,
$\mathcal I_y^{\mathrm{obs}}$ those of $y$, and
$\mathcal I_{y,c}^{\mathrm{obs}}$ those of $(y,c)$.
\begin{equation}
\begin{aligned}
E_{\mathrm{id}}
&=\frac{1}{|\mathcal I^{\mathrm{obs}}|}
\sum_{i\in\mathcal I^{\mathrm{obs}}}
\left(1-(z_i^s)^\top\mu_{y_i^s}^s\right),\\
E_{\mathrm{inter}}
&=\frac{1}{|\mathcal I^{\mathrm{obs}}|}
\sum_{i\in\mathcal I^{\mathrm{obs}}}
\underset{y'\neq y_i^s}{\operatorname{LSE}^{+}}
\left[
\frac{(z_i^s)^\top(\mu_{y'}^s-\mu_{y_i^s}^s)+m_s}{\tau_s}
\right],\\
E_{\mathrm{xcam}}
&=\frac{1}{|\mathcal P^{\mathrm{obs}}|}
\sum_{(y,c_1,c_2)\in\mathcal P^{\mathrm{obs}}}
\left[1-(p_{y,c_1}^{\mathrm{obs}})^\top
p_{y,c_2}^{\mathrm{obs}}\right].
\end{aligned}
\label{eq:sde-components}
\end{equation}
Here $\operatorname{LSE}^{+}[u_a]=\log(1+\sum_a e^{u_a})$;
$m_s,\tau_s$ are the source margin and temperature, and
$\mathcal P^{\mathrm{obs}}$ contains same-identity cross-camera prototype
pairs. Thus the terms measure identity compactness, inter-identity separation,
and cross-camera consistency. At source state $\theta_s^{(\tau)}$, SDE is
\begin{equation}
\begin{aligned}
E_s^{(\tau)}(\theta)
&=
\sum_{m\in\mathcal{M}_s}
\lambda_m
\frac{E_m(\theta)}{\operatorname{sg}[E_m(\theta_s^{(\tau)})]+\varepsilon_0},\\
\mathcal{M}_s
&=
\{
\mathrm{id},
\mathrm{inter},
\mathrm{xcam}
\},
\end{aligned}
\label{eq:sde-total}
\end{equation}
Here $\operatorname{sg}$ denotes stop-gradient, $\lambda_m\geq0$, and
$\sum_m\lambda_m=1$. Lower SDE means more reliable held-out source structure.

At target round $r$, DBSCAN gives $\hat y_j^r$ ($-1$ denotes an outlier) and
the inlier set $\mathcal T_{\mathrm{in}}^r$. For anchors
$j\in\mathcal A_r$ with inlier neighbors
$\mathcal M_j^r\subseteq\mathcal N_K^r(j)$, define
\begin{equation}
\omega_{jk}^r=
\frac{\exp((z_j^t)^\top z_k^t/\tau_n)}
{\sum_{\ell\in\mathcal M_j^r}
\exp((z_j^t)^\top z_\ell^t/\tau_n)},\quad
z_j^t=\operatorname{norm}(f_\theta(x_j^t)),
\label{eq:tse-affinity}
\end{equation}
where $K$ and $\tau_n$ are the neighbor count and temperature. Let
$\mathcal P_r=\{(j,k):j\in\mathcal A_r,k\in\mathcal M_j^r\}$ and
$\mathcal P_r^{\mathrm{xc}}=\{(j,k)\in\mathcal P_r:c_j^t\neq c_k^t\}$.
The local target metrics are
\begin{equation}
\begin{aligned}
E_{\mathrm{conf}}^{(r)}
&=\frac{1}{|\mathcal A_r|}
\sum_{(j,k)\in\mathcal P_r}
\omega_{jk}^r\mathbf 1[\hat y_j^r\neq\hat y_k^r],\\
E_{\mathrm{conn}}^{(r)}
&=1-
\frac{\sum_{(j,k)\in\mathcal P_r^{\mathrm{xc}}}
\omega_{jk}^r\mathbf 1[\hat y_j^r=\hat y_k^r]}
{\sum_{(j,k)\in\mathcal P_r^{\mathrm{xc}}}
\omega_{jk}^r+\varepsilon_0}.
\end{aligned}
\label{eq:tse-local}
\end{equation}
For pseudo-cluster prototype
$\mu_\gamma^r=\operatorname{norm}(\sum_{j:\hat y_j^r=\gamma}z_j^t)$, let
$\mathcal Q_j^r$ contain the $K_c$ nearest competing clusters and set
$\chi_{j\gamma}^r=((z_j^t)^\top\mu_\gamma^r-
(z_j^t)^\top\mu_{\hat y_j^r}^r+m_t)/\tau_t$, where $m_t,\tau_t$ are the
target margin and temperature. The global target metrics are
\begin{equation}
\begin{aligned}
E_{\mathrm{sep}}^{(r)}
&=\frac{1}{|\mathcal T_{\mathrm{in}}^r|}
\sum_{j\in\mathcal T_{\mathrm{in}}^r}
\log\left(1+\sum_{\gamma\in\mathcal Q_j^r}
e^{\chi_{j\gamma}^r}\right),\\
E_{\mathrm{traj}}^{(r)}
&=\frac{1}{|\mathcal A_r|}
\sum_{j\in\mathcal A_r}
\left[1-J_{\mathrm{sj}}
(\boldsymbol\omega_j^r,\boldsymbol\omega_j^{r-1})\right],
\end{aligned}
\label{eq:tse-global}
\end{equation}
where
$J_{\mathrm{sj}}(a,b)=\langle a,b\rangle/
(\|a\|_2^2+\|b\|_2^2-\langle a,b\rangle+\varepsilon_0)$ compares
zero-padded consecutive affinity vectors, and
$E_{\mathrm{traj}}^{(1)}=0$. These four terms measure local pseudo-label
conflict, cross-camera disconnection, cluster confusion, and neighborhood
drift. With fixed labels, supports, competing clusters, and trajectory
reference collected in $\Omega_r$, TSE is
\begin{equation}
\begin{aligned}
E_t^{(r)}(\theta)
&=
\sum_{m\in\mathcal M_t}
\alpha_m
\frac{E_m^{(r)}(\theta)}
{\operatorname{sg}[E_m^{(r)}(\theta_r)]+\varepsilon_0},\\
\mathcal M_t
&=
\{
\mathrm{conf},
\mathrm{conn},
\mathrm{sep},
\mathrm{traj}
\},
\end{aligned}
\label{eq:tse-total}
\end{equation}
where $\theta_r$ is the pre-probe model, $\alpha_m\geq0$,
$\sum_m\alpha_m=1$, and $\varepsilon_0>0$ stabilizes normalized ratios.
Invalid or empty observer contexts are skipped and create no response. Lower
TSE means better current target structure. Complete bookkeeping and empty-set
rules are in the supplement.

\paragraph{Stage 1(a): In-Run Structural Response Estimation.}
\label{sec:isre}
ISRE evaluates a temporary source-unit update at source-pretraining states
$\tau$ and target-adaptation rounds $r$, jointly indexed by
$\kappa\in\mathcal K=\{(s,\tau)\}_{\tau\in\mathcal R_s}
\cup\{(t,r)\}_{r\in\mathcal R_t}$.

At state $\kappa$, ISRE virtually updates only the embedding head
$\varphi_\kappa$, with the backbone fixed. The structural observer is
\begin{equation}
\mathcal E_\kappa(\varphi)
=
\begin{cases}
E_s^{(\tau)}(\psi_s^{(\tau)},\varphi),
& \kappa=(s,\tau),\\
E_t^{(r)}(\psi_r,\varphi;\Omega_r),
& \kappa=(t,r),
\end{cases}
\label{eq:isre-observer}
\end{equation}
where $\mathcal R_s$ and $\mathcal R_t$ are the source and target valuation
states. The context $\Omega_r$ fixes pseudo labels, KNN supports, and the
trajectory reference during a target-side probe.

For source unit $\nu$, let $\mathcal B_\nu$ be an equal-sized source batch.
Its mean supervised loss and unit gradient are
\begin{equation}
\begin{aligned}
\bar\ell_\nu^\kappa(\varphi)
&=
\frac{1}{|\mathcal B_\nu|}
\sum_{i\in\mathcal B_\nu}
\ell_{\mathrm{sup}}
(x_i^s,y_i^s;\psi_\kappa,\varphi),\\
g_{\kappa,\nu}
&=
\left.
\nabla_\varphi\bar\ell_\nu^\kappa(\varphi)
\right|_{\varphi=\varphi_\kappa}.
\end{aligned}
\label{eq:isre-unit-gradient}
\end{equation}

The exact virtual energy decrease and its first-order ISRE estimate are
\begin{equation}
\begin{aligned}
q_{\kappa,\nu}
&=
\mathcal E_\kappa(\varphi_\kappa)
-
\mathcal E_\kappa
(\varphi_\kappa-\eta_\kappa g_{\kappa,\nu}),\\
h_\kappa
&=
\nabla_\varphi\mathcal E_\kappa(\varphi_\kappa),\\
\widehat q_{\kappa,\nu}
&=
\eta_\kappa\langle h_\kappa,g_{\kappa,\nu}\rangle .
\end{aligned}
\label{eq:isre-response}
\end{equation}
Here $\eta_\kappa>0$ is the virtual step size; the update is discarded.
Importantly, $g_{\kappa,\nu}$ is always the supervised gradient of source unit
$\nu$, including at $\kappa=(t,r)$; only the model state and observer gradient
change on the target trajectory. To make the two cases explicit, define
\begin{equation}
\begin{aligned}
g_{s,\tau,\nu}^{\mathrm{src}}&:=g_{(s,\tau),\nu},
&h_s^{(\tau)}&:=h_{(s,\tau)},\\
g_{t,r,\nu}^{\mathrm{src}}&:=g_{(t,r),\nu},
&h_t^{(r)}&:=h_{(t,r)},\\
\widehat q_{s,\nu}^{(\tau)}
&=\eta_{(s,\tau)}
\langle h_s^{(\tau)},g_{s,\tau,\nu}^{\mathrm{src}}\rangle,
&\widehat q_{t,\nu}^{(r)}
&=\eta_{(t,r)}
\langle h_t^{(r)},g_{t,r,\nu}^{\mathrm{src}}\rangle .
\end{aligned}
\label{eq:isre-stage-response}
\end{equation}

\paragraph{Proposition 1 (in-run response accuracy).}
Fix the observer context at $\kappa$. If $\mathcal E_\kappa$ has an
$L_\kappa$-Lipschitz gradient on the virtual-update segment, then
\begin{equation}
\left|
q_{\kappa,\nu}
-
\widehat q_{\kappa,\nu}
\right|
\leq
\frac{L_\kappa\eta_\kappa^2}{2}
\|g_{\kappa,\nu}\|_2^2 .
\label{eq:isre-error}
\end{equation}

\paragraph{Proof.}
The descent lemma expands
$\mathcal E_\kappa(\varphi_\kappa-\eta_\kappa g_{\kappa,\nu})$
around $\varphi_\kappa$ with remainder at most the right-hand side of
Eq.~\eqref{eq:isre-error}. Substitution of Eq.~\eqref{eq:isre-response}
proves the claim.
\hfill$\square$

Thus, one $h_\kappa$ serves all units at a checkpoint; each unit needs only
$g_{\kappa,\nu}$ and an inner product, without retraining or graph rebuilding.

\paragraph{Proposition 2 (deletion-effect approximation).}
Let $\varphi_s$ and $\varphi_s^{-\nu}$ be local source-pretraining solutions
with and without unit $\nu$, respectively. Let $\bar\ell_\nu^s$ be its mean
pretraining loss, and let $\mathcal G_r$ be target training inside a fixed
active region, with
$\varphi_r=\mathcal G_r(\varphi_s)$ and
$\varphi_r^{-\nu}=\mathcal G_r(\varphi_s^{-\nu})$. Write
$\delta_{r,\nu}^{-}:=\varphi_r^{-\nu}-\varphi_r$,
$g_{t,r,\nu}^{\mathrm{src}}:=g_{(t,r),\nu}$,
$h_t^{(r)}:=h_{(t,r)}$, and $\eta_{t,r}:=\eta_{(t,r)}$.
If, for a common $\beta_r>0$,
\[
\left\|
\delta_{r,\nu}^{-}
-\beta_r\eta_{t,r}g_{t,r,\nu}^{\mathrm{src}}
\right\|_2
\leq\epsilon_{r,\nu}^{\mathrm{tr}},
\]
and $E_t^{(r)}(\cdot;\Omega_r)$ is $L_r^t$-smooth, then the local deletion
effect
$\Delta_{r,\nu}^{-}
:=E_t^{(r)}(\varphi_r^{-\nu};\Omega_r)
-E_t^{(r)}(\varphi_r;\Omega_r)$ obeys
\begin{equation}
\left|
\Delta_{r,\nu}^{-}
-\beta_r\widehat q_{t,\nu}^{(r)}
\right|
\leq
\underbrace{
\|h_t^{(r)}\|_2\epsilon_{r,\nu}^{\mathrm{tr}}
+\frac{L_r^t}{2}\|\delta_{r,\nu}^{-}\|_2^2
}_{B_{r,\nu}} .
\label{eq:deletion-bound}
\end{equation}
Consequently, the deletion-effect order of $\nu_i,\nu_j$ is preserved whenever
$\beta_r(\widehat q_{t,\nu_i}^{(r)}-\widehat q_{t,\nu_j}^{(r)})
>B_{r,\nu_i}+B_{r,\nu_j}$.

\paragraph{Proof.}
Taylor expansion gives
$\Delta_{r,\nu}^{-}
=\langle h_t^{(r)},\delta_{r,\nu}^{-}\rangle
+\mathcal O(\|\delta_{r,\nu}^{-}\|_2^2)$.
Subtract
$\beta_r\widehat q_{t,\nu}^{(r)}
=\langle h_t^{(r)},
\beta_r\eta_{t,r}g_{t,r,\nu}^{\mathrm{src}}\rangle$
and apply Cauchy--Schwarz and smoothness to obtain
Eq.~\eqref{eq:deletion-bound}; disjoint error intervals give the ordering
condition. The supplement derives $\epsilon_{r,\nu}^{\mathrm{tr}}$ from
source leave-one-unit-out influence and the target-training map.
\hfill$\square$

\paragraph{Stage 1(b): Dual-Utility Value Space.}
\label{sec:dual-value}
At state $\kappa$, let $\mathcal V_\kappa\subseteq\mathcal V$ denote the
nonempty identity-camera-balanced pool of units evaluated at that state. An
empty pool causes the checkpoint to be skipped. We robustly calibrate the
recorded responses using
$b_\kappa=\operatorname{Med}_{\nu\in\mathcal V_\kappa}
\widehat q_{\kappa,\nu}$ and
$d_\kappa=1.4826\,\operatorname{MAD}_{\nu\in\mathcal V_\kappa}
\widehat q_{\kappa,\nu}+\varepsilon_0$.
For each unit $\nu$, let $\mathcal O_\nu^s$ contain its observed source
valuation states, $\mathcal O_\nu^t$ contain its observed target valuation
rounds, and define
$\mathcal W_\nu^s=\mathcal O_\nu^s$ and
$\mathcal W_{r,\nu}
=\operatorname{Last}_L(\mathcal O_\nu^t\cap\mathcal R_t^{\leq r})$,
where $\mathcal R_t^{\leq r}$ contains target valuation checkpoints no later
than $r$. Thus, $L$ counts observed valuation checkpoints rather than all
training rounds. For nonempty source and target windows, we compute
\begin{equation}
\begin{aligned}
\widetilde q_{\kappa,\nu}
&=
\operatorname{clip}
\left(
\frac{\widehat q_{\kappa,\nu}-b_\kappa}{d_\kappa},
-b_{\mathrm{clip}},b_{\mathrm{clip}}
\right),\\
U_s(\nu)
&=
\frac{1}{|\mathcal W_\nu^s|}
\sum_{\tau\in\mathcal W_\nu^s}
\widetilde q_{s,\nu}^{(\tau)},\\
U_t^{(r)}(\nu)
&=
\frac{1}{|\mathcal W_{r,\nu}|}
\sum_{\ell\in\mathcal W_{r,\nu}}
\widetilde q_{t,\nu}^{(\ell)},\\
V_t^{(r)}(\nu)
&=
\frac{1}{|\mathcal W_{r,\nu}|}
\sum_{\ell\in\mathcal W_{r,\nu}}
\left(
\widetilde q_{t,\nu}^{(\ell)}-U_t^{(r)}(\nu)
\right)^2 .
\end{aligned}
\label{eq:dual-utility-trajectory}
\end{equation}
In the sums,
$\widetilde q_{s,\nu}^{(\tau)}
:=\widetilde q_{(s,\tau),\nu}$ and
$\widetilde q_{t,\nu}^{(r)}
:=\widetilde q_{(t,r),\nu}$.
Here, MAD is the median absolute deviation and
$b_{\mathrm{clip}}>0$ is the clipping bound.
$U_s$ summarizes source reliability, $U_t^{(r)}$ measures recent
target benefit, and $V_t^{(r)}$ captures its temporal uncertainty.
Both utilities summarize responses centered at their checkpoint medians. Their signs define four relative roles: transferable
$(+,+)$, source-only $(+,-)$, complementary $(-,+)$, and
low-priority $(-,-)$.

\subsection{Trajectory-Guided Valuation-Calibrated Adaptation}
\label{sec:prs}

\paragraph{Stage 2(c): Promote--Retain--Suppress Reweighting.}
Let $R$ be the final target round and
$n_\nu=|\mathcal W_{R,\nu}|$ the number of recent target observations.
With fixed source floor $T_s^-$ and target promote/suppress thresholds
$T_t^+,T_t^-$, define
\begin{equation}
C_\nu^{\mathrm P}=
[U_s(\nu)\geq T_s^-]
\land
[U_t^{(R)}(\nu)\geq T_t^+].
\label{eq:prs-promote}
\end{equation}
and
\begin{equation}
\begin{aligned}
C_\nu^{\mathrm S}=
&[U_t^{(R)}(\nu)\leq T_t^-]\\
&\lor
\bigl(
[U_s(\nu)<T_s^-]
\land
[U_t^{(R)}(\nu)<T_t^+]
\bigr).
\end{aligned}
\label{eq:prs-suppress}
\end{equation}
The PRS state and the corresponding source-unit weight are assigned as
\begin{equation}
(s_\nu,w_\nu^{\mathrm{src}})
=
\begin{cases}
(\mathrm P,w_{\mathrm{pro}}),
& \substack{C_\nu^{\mathrm P},\ V_t^{(R)}(\nu)\leq T_v,\\
  n_\nu\geq n_{\min}},\\
(\mathrm S,w_{\mathrm{sup}}),
& \substack{C_\nu^{\mathrm S},\ V_t^{(R)}(\nu)\leq T_v,\\
  n_\nu\geq n_{\min}},\\
(\mathrm R,1),
& \text{otherwise},
\end{cases}
\label{eq:prs-weight}
\end{equation}
where $\mathrm P$, $\mathrm R$, and $\mathrm S$ denote Promote, Retain,
and Suppress, respectively, and $T_v$ is the stability threshold. We allow
$w_{\mathrm{pro}}\geq1$ and
$0\leq w_{\mathrm{sup}}\leq1$. Units with a missing source or target window,
or with unstable or insufficient target observations relative to the minimum
count $n_{\min}$, are retained with unit weight. The dual utilities
are used only to assign these data weights.

\paragraph{Stage 2(d): Prototype-Routed Weighted Optimization.}
After Stage~1, the valuation model is discarded and the final adaptation
restarts from the same source-pretrained checkpoint $\theta_s$. As shown in
Fig.~\ref{fig:overview}(d), the fixed PRS weights
$w_\nu^{\mathrm{src}}$ directly reweight source replay.
At round $r$, source-unit prototypes $p_\nu^{s,(r)}$ and target-cluster
prototypes $p_\gamma^{t,(r)}$ are computed in the current feature space of
$\theta_r^{(2)}$. For each target cluster $\gamma\in\mathcal C_r$, the PRS
weights of its $K_p$ nearest source units
$\mathcal M_\gamma^{p,(r)}$ are routed as
\begin{equation}
\begin{aligned}
\rho_{\gamma\nu}^{(r)}
&=
\underset{\nu\in\mathcal M_\gamma^{p,(r)}}{\operatorname{softmax}}
\left(
\frac{(p_\gamma^{t,(r)})^\top p_\nu^{s,(r)}}{\tau_p}
\right),\\
\widetilde w_\gamma^{(r)}
&=
\sum_{\nu\in\mathcal M_\gamma^{p,(r)}}
\rho_{\gamma\nu}^{(r)}w_\nu^{\mathrm{src}},\\
w_\gamma^{\mathrm{tgt},(r)}
&=
\frac{\widetilde w_\gamma^{(r)}}
{\frac{1}{|\mathcal C_r|}
\sum_{\gamma'\in\mathcal C_r}\widetilde w_{\gamma'}^{(r)}
+\varepsilon_0}.
\end{aligned}
\label{eq:source-target-routing}
\end{equation}
Prototype similarity only routes the estimated source-unit weights and does not define their value. Each source sample inherits $w_{\nu(i)}^{\mathrm{src}}$, while each target inlier inherits the weight of its current pseudo-cluster. The original host objective is reweighted as
\begin{equation}
\begin{aligned}
\mathcal L^{(r)}
&=
\mathbb E_{j\in\mathcal B_t}
\left[
w_{\hat y_{j,r}^t}^{\mathrm{tgt},(r)}
\ell_{\mathrm{tgt}}^{\mathrm{host}}
(x_j^t,\hat y_{j,r}^t)
\right]\\
&\quad+
\lambda_{\mathrm{src}}
\mathbb E_{i\in\mathcal B_s}
\left[
w_{\nu(i)}^{\mathrm{src}}
\ell_{\mathrm{src}}^{\mathrm{host}}
(x_i^s,y_i^s)
\right].
\end{aligned}
\label{eq:valuation-calibrated-objective}
\end{equation}
Thus, Stage~2(d) jointly combines PRS-weighted source replay and
prototype-routed target reweighting without introducing an additional loss.

\begin{figure}[t]
    \centering
    \includegraphics[width=\columnwidth]{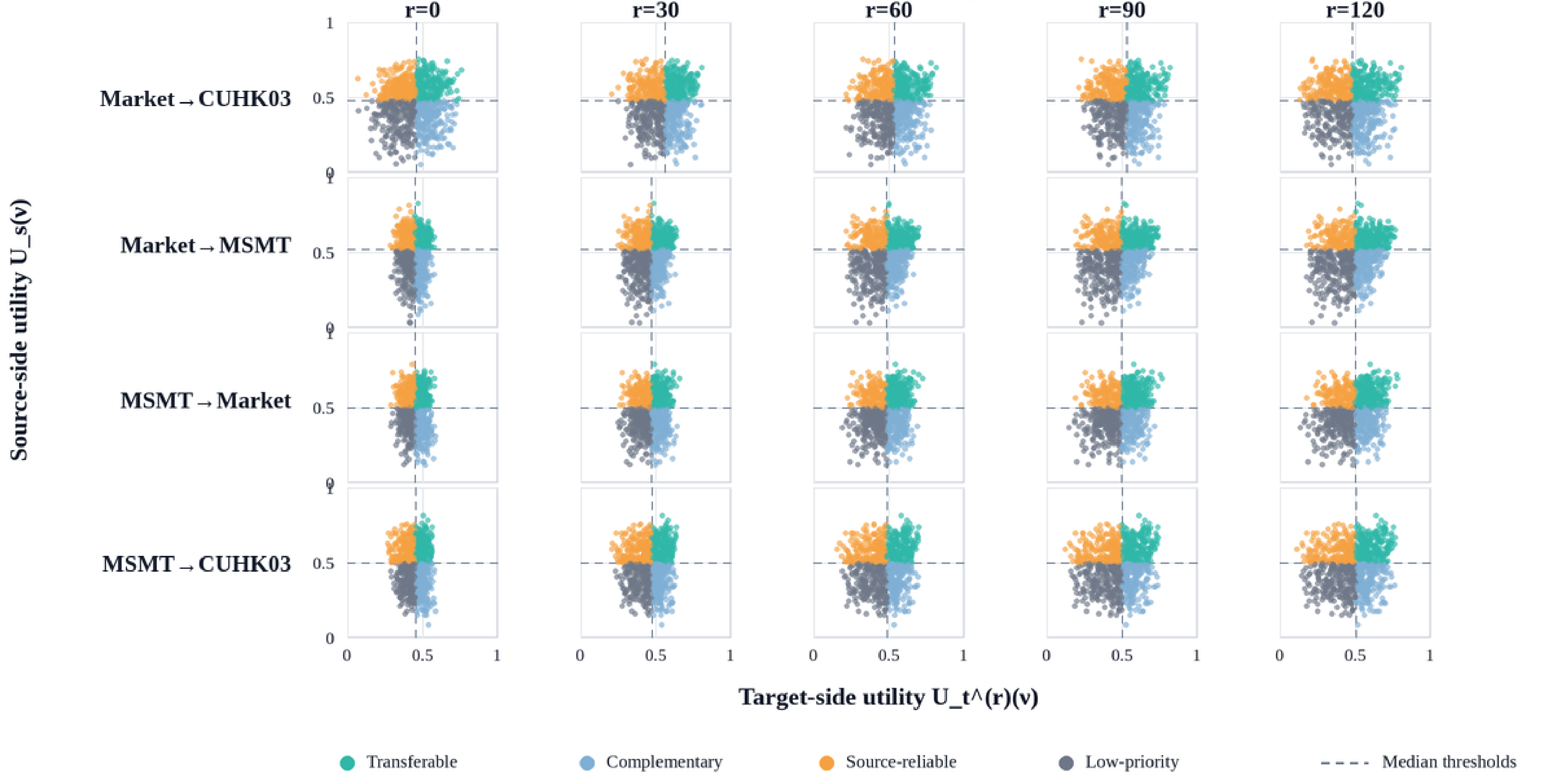}
    \caption{
Evolution of source-unit dual-utility roles across target adaptation rounds, with rows denoting transfer directions, columns denoting valuation checkpoints, and each point representing a unit in the $(U_s,U_t^{(r)})$ space.
}
    \label{fig:quad-value-spaces}
\end{figure}

\providecommand{\OGain}[2]{\textbf{#1}\,{\scriptsize $(+#2)$}}
\begin{table*}[!htbp]
\begingroup
\centering
\footnotesize

\setlength{\tabcolsep}{2.1pt}
\renewcommand{\arraystretch}{0.92}
\setlength{\extrarowheight}{-0.05pt}

\setlength{\abovecaptionskip}{1.5pt}
\setlength{\belowcaptionskip}{0.5pt}

\vspace{-0.5mm}
\begin{threeparttable}
\begin{adjustbox}{max width=\textwidth}
\begin{tabular}{@{}l|c|l||cc|cc||cc|cc||cc@{}}
\hline
\multirow{3}{*}{Model}
& \multirow{3}{*}{Venue}
& \multirow{3}{*}{Variant}
& \multicolumn{4}{c||}{Target: MSMT17}
& \multicolumn{4}{c||}{Target: Market-1501}
& \multicolumn{2}{c}{Target: CUHK03} \\
\cline{4-13}
& &
& \multicolumn{2}{c|}{M$\rightarrow$MS}
& \multicolumn{2}{c||}{C$\rightarrow$MS}
& \multicolumn{2}{c|}{MS$\rightarrow$M}
& \multicolumn{2}{c||}{C$\rightarrow$M}
& \multicolumn{2}{c}{M$\rightarrow$C} \\
\cline{4-13}
& &
& R1 & mAP
& R1 & mAP
& R1 & mAP
& R1 & mAP
& R1 & mAP \\
\hline\hline


\multirow{2}{*}{MMT~\cite{Ge_2020_ICLR}}
& \multirow{2}{*}{ICLR'20}
& Reproduced
& 49.2 & 22.9
& 30.9 & 13.5
& 89.3 & 75.6
& \NA & \NA
& \NA & \NA \\
& &
\OursCell{+Ours}
& \OGain{53.1}{3.9} & \OGain{26.8}{3.9}
& \OGain{35.4}{4.5} & \OGain{17.5}{4.0}
& \OGain{90.5}{1.2} & \OGain{77.4}{1.8}
& \ONA & \ONA
& \ONA & \ONA \\
\cline{1-13}

\multirow{2}{*}{DG-Net++~\cite{Zou_2020_DGNetPP}}
& \multirow{2}{*}{ECCV'20}
& Reproduced
& 48.4 & 22.1
& \NA & \NA
& 83.1 & 64.6
& \NA & \NA
& \NA & \NA \\
& &
\OursCell{+Ours}
& \OGain{52.9}{4.5} & \OGain{26.1}{4.0}
& \ONA & \ONA
& \OGain{84.9}{1.8} & \OGain{67.0}{2.4}
& \ONA & \ONA
& \ONA & \ONA \\
\hline


\multirow{2}{*}{UNRN~\cite{Zheng_2021_UNRN}}
& \multirow{2}{*}{AAAI'21}
& Reproduced
& 52.4 & 25.3
& \NA & \NA
& 91.9 & 78.1
& \NA & \NA
& \NA & \NA \\
& &
\OursCell{+Ours}
& \OGain{56.1}{3.7} & \OGain{28.7}{3.4}
& \ONA & \ONA
& \OGain{93.1}{1.2} & \OGain{80.0}{1.9}
& \ONA & \ONA
& \ONA & \ONA \\
\cline{1-13}

\multirow{2}{*}{TransReID~\cite{He_2021_TransReID}}
& \multirow{2}{*}{ICCV'21}
& Reproduced
& 46.0 & 24.0
& \NA & \NA
& 75.5 & 54.2
& \NA & \NA
& \NA & \NA \\
& &
\OursCell{+Ours}
& \OGain{51.7}{5.7} & \OGain{27.4}{3.4}
& \ONA & \ONA
& \OGain{77.5}{2.0} & \OGain{58.0}{3.8}
& \ONA & \ONA
& \ONA & \ONA \\
\hline


\multirow{2}{*}{RESL~\cite{Li_2022_RESL}}
& \multirow{2}{*}{AAAI'22}
& Reproduced
& 64.8 & 33.6
& \NA & \NA
& \NA & \NA
& \NA & \NA
& \NA & \NA \\
& &
\OursCell{+Ours}
& \OGain{67.2}{2.4} & \OGain{36.8}{3.2}
& \ONA & \ONA
& \ONA & \ONA
& \ONA & \ONA
& \ONA & \ONA \\
\cline{1-13}

\multirow{2}{*}{P$^{2}$LR~\cite{Han_2022_AAAI_P2LR}}
& \multirow{2}{*}{AAAI'22}
& Reproduced
& 58.8 & 29.0
& \NA & \NA
& \NA & \NA
& \NA & \NA
& \NA & \NA \\
& &
\OursCell{+Ours}
& \OGain{62.4}{3.6} & \OGain{32.5}{3.5}
& \ONA & \ONA
& \ONA & \ONA
& \ONA & \ONA
& \ONA & \ONA \\
\hline


\multirow{2}{*}{CaCL~\cite{Lee_2023_ICCV}}
& \multirow{2}{*}{ICCV'23}
& Reproduced
& 66.6 & 36.5
& \NA & \NA
& 93.8 & 84.7
& \NA & \NA
& \NA & \NA \\
& &
\OursCell{+Ours}
& \OGain{68.6}{2.0} & \OGain{38.8}{2.3}
& \ONA & \ONA
& \OGain{94.2}{0.4} & \OGain{85.7}{1.0}
& \ONA & \ONA
& \ONA & \ONA \\
\cline{1-13}

\multirow{2}{*}{CLIP-ReID~\cite{li2023clip}}
& \multirow{2}{*}{AAAI'23}
& Reproduced
& 52.6 & 26.8
& \NA & \NA
& 83.4 & 67.5
& \NA & \NA
& \NA & \NA \\
& &
\OursCell{+Ours}
& \OGain{55.0}{2.4} & \OGain{29.7}{2.9}
& \ONA & \ONA
& \OGain{85.0}{1.6} & \OGain{69.8}{2.3}
& \ONA & \ONA
& \ONA & \ONA \\
\hline


\multirow{2}{*}{MCC-DCL~\cite{Tian_2024_MCCDCL}}
& \multirow{2}{*}{CEE'24}
& Reproduced
& 66.7 & 36.2
& \NA & \NA
& 94.8 & 85.8
& \NA & \NA
& \NA & \NA \\
& &
\OursCell{+Ours}
& \OGain{68.9}{2.2} & \OGain{38.7}{2.5}
& \ONA & \ONA
& \OGain{95.1}{0.3} & \OGain{86.5}{0.7}
& \ONA & \ONA
& \ONA & \ONA \\
\cline{1-13}

\multirow{2}{*}{CORE-ReID~\cite{Nguyen_2024_COREReID}}
& \multirow{2}{*}{Software'24}
& Reproduced
& 69.5 & 41.9
& 67.3 & 40.4
& \NA & \NA
& 93.6 & 83.6
& 61.0 & 62.9 \\
& &
\OursCell{+Ours}
& \OGain{70.8}{1.3} & \OGain{43.4}{1.5}
& \OGain{68.4}{1.1} & \OGain{41.8}{1.4}
& \ONA & \ONA
& \OGain{93.9}{0.3} & \OGain{84.4}{0.8}
& \OGain{62.0}{1.0} & \OGain{64.1}{1.2} \\
\hline


\multirow{2}{*}{CRS~\cite{Mao_2023_CRS}}
& \multirow{2}{*}{JSJTU'25}
& Reproduced
& 43.6 & 22.9
& 42.5 & 22.2
& \NA & \NA
& 82.5 & 65.3
& \NA & \NA \\
& &
\OursCell{+Ours}
& \OGain{47.6}{4.0} & \OGain{26.7}{3.8}
& \OGain{46.3}{3.8} & \OGain{25.7}{3.5}
& \ONA & \ONA
& \OGain{83.9}{1.4} & \OGain{67.3}{2.0}
& \ONA & \ONA \\
\cline{1-13}

\multirow{2}{*}{CORE-ReID V2~\cite{Nguyen_2025_COREReIDV2}}
& \multirow{2}{*}{AI Sensors'25}
& Reproduced
& 71.3 & 44.1
& 68.7 & 40.7
& \NA & \NA
& 93.9 & 84.5
& 66.9 & 66.4 \\
& &
\OursCell{+Ours}
& \OGain{72.0}{0.7} & \OGain{44.8}{0.7}
& \OGain{69.6}{0.9} & \OGain{41.7}{1.0}
& \ONA & \ONA
& \OGain{94.1}{0.2} & \OGain{85.0}{0.5}
& \OGain{67.6}{0.7} & \OGain{67.2}{0.8} \\
\hline

\end{tabular}
\end{adjustbox}
\vspace{0.8mm}
\begin{minipage}{0.98\textwidth}
\scriptsize
\setlength{\parskip}{0pt}
\raggedright
\emph{Note.}
M, C, and MS denote Market-1501, CUHK03, and MSMT17. A dash denotes unavailable host code or results.
Each pair shares initialization, clustering schedule, seeds, and final adaptation steps. DUSV adds a valuation pass.
\end{minipage}

\end{threeparttable}
\vspace{-1mm}
\endgroup

\caption{
Single-source UDA ReID comparison on Market-1501,
CUHK03, and MSMT17.
Methods are ordered chronologically, with each host method followed by
its DUSV plug-in variant.
}
\label{tab:single-source-cross-domain-ours}
\end{table*}

\section{Experiments}
\label{sec:experiments}

\subsection{Datasets and Implementation Details}

\textbf{Datasets. }We evaluate the single-source transfer protocols in
Table~\ref{tab:single-source-cross-domain-ours} on
Market-1501~\cite{zheng2015scalable}, MSMT17~\cite{wei2018person}, and
CUHK03~\cite{li2014deepreid}. We report mAP and CMC Rank-1/Rank-5/Rank-10
when available.

\begin{table}[t]
\centering
\scriptsize
\setlength{\tabcolsep}{3.0pt}
\renewcommand{\arraystretch}{1.06}

\resizebox{\columnwidth}{!}{%
\begin{tabular}{lccccc}
\toprule
Method
& mAP
& Rank-1
& Rank-5
& $\Delta$mAP
& $\Delta$R1 \\
\midrule
baseline
& $23.98\pm0.14$
& $46.02\pm0.22$
& $57.17\pm0.21$
& $0.00$
& $0.00$ \\

MW-Net~\cite{Shu_2019_NeurIPS}
& $23.20\pm0.19$
& $45.96\pm0.27$
& $56.93\pm0.25$
& $-0.78$
& $-0.06$ \\

LESS~\cite{Xia_2024_LESS}
& $24.37\pm0.17$
& $47.87\pm0.14$
& $58.46\pm0.21$
& $+0.39$
& $+1.85$ \\

SAVA~\cite{SAVA_2024}
& $26.22\pm0.15$
& $49.76\pm0.21$
& $61.27\pm0.19$
& $+2.24$
& $+3.74$ \\

KAIROS~\cite{Zhu_2025_KAIROS}
& $\underline{26.78\pm0.13}$
& $\underline{50.71\pm0.17}$
& $61.92\pm0.16$
& \underline{$+2.80$}
& \underline{$+4.69$} \\
\midrule

DUSV (Image)
& $25.91\pm0.19$
& $48.82\pm0.22$
& $59.91\pm0.26$
& $+1.93$
& $+2.80$ \\

DUSV (Identity)
& $26.16\pm0.16$
& $50.21\pm0.17$
& \underline{$62.07\pm0.16$}
& $+2.18$
& $+4.19$ \\

DUSV (ID--Cam)
& $\mathbf{27.44\pm0.11}$
& $\mathbf{51.70\pm0.16}$
& $\mathbf{62.79\pm0.15}$
& \textbf{$+3.46$}
& \textbf{$+5.68$} \\
\bottomrule
\end{tabular}%
}
\caption{
Comparison with data valuation and reweighting methods on
Market-1501$\rightarrow$MSMT17 using TransReID.
Results are averaged over three runs, with gains computed from
the baseline means.
}
\label{tab:data-selection-reweighting}
\end{table}

\paragraph{Implementation Details.} 
The source fitting/observer split is generated once before training by a
fixed-seed 80/20 identity-level partition. Images are resized to $256\times128$ and trained with AdamW using a learning rate of $3.5\times10^{-4}$, weight decay $5\times10^{-4}$, and
mini-batches of 128 images with 8 instances per pseudo identity. Target
adaptation runs for 50 epochs with 200 iterations per epoch; DBSCAN uses
Jaccard distance with $k_1=30$, $k_2=6$, and
$\varepsilon_{\mathrm{db}}=0.6$, excluding outliers. Source responses are accumulated across
source-pretraining valuation states, while target responses are estimated
every $\Delta r=2$ rounds using $N_v=64$ identity-camera-balanced units and
the latest $L=5$
observations. We set $\eta=5\times10^{-4}$, $T_v=0.20$,
$(w_{\mathrm{pro}},w_{\mathrm{sup}})=(1.2,0.3)$, and $K_p=5$. The weighted
adaptation pass restarts from the same source checkpoint and jointly optimizes
source replay and target self-training. The source-valuation controls use the same settings as the reproduced
baselines.
\textbf{Training efficiency.} Each checkpoint reuses one observer gradient for $N_v$ units at a cost of
$\mathcal C_{\mathrm{obs}}+N_v\mathcal C_{\mathrm{unit}}+N_v\mathcal O(d_\varphi)$.
On Market-1501$\rightarrow$MSMT17 (one RTX 5090), valuation took 4.80\,h. Using the measured host time (5.35\,h) as a Stage~2 proxy gives an estimated total of 10.15\,h ($1.90\times$ the host cost).

\subsection{Dual-Utility Assessment of Source Data}

\begin{figure}[!t]
    \centering
    \includegraphics[width=\columnwidth]{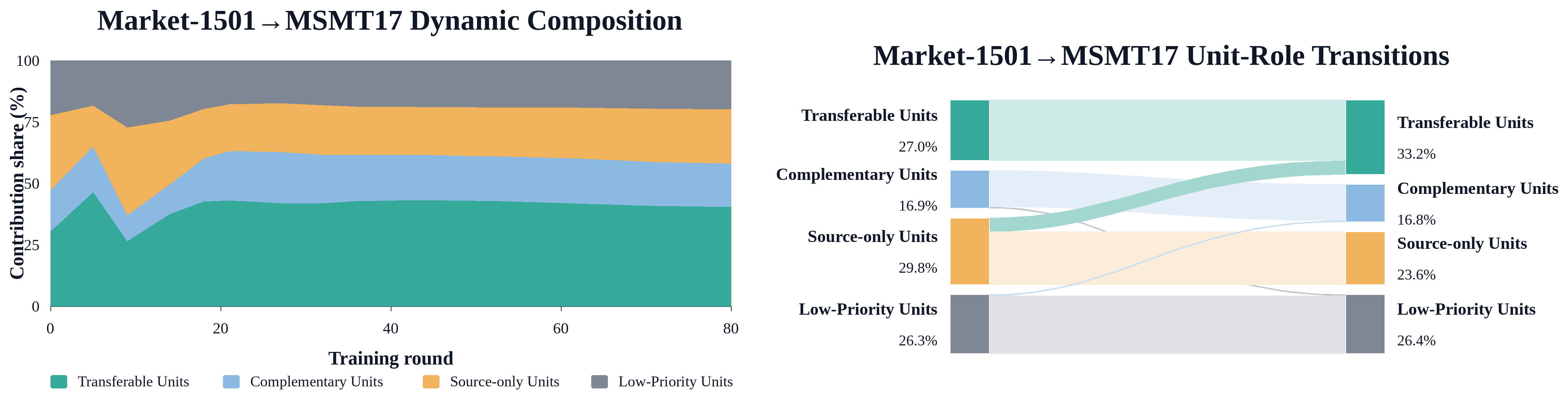}
    \caption{In-run valuation captures dual-utility role transitions on Market-1501$\rightarrow$MSMT17.
    Left: role composition over training rounds. Right: initial-to-final role
    transitions.}
    \label{fig:inrun-valuation}
\vspace{-2mm}
\end{figure}

Fig.~\ref{fig:quad-value-spaces} and~\ref{fig:inrun-valuation}
show that source-unit utility depends on both the target domain and the
adaptation stage. In Fig.~\ref{fig:quad-value-spaces}, the same source units
move between dual-utility regions as adaptation proceeds and receive different
final assessments when Market-1501 is adapted to different target domains.
Fig.~\ref{fig:inrun-valuation} provides a more detailed view of this process
on Market-1501$\rightarrow$MSMT17. Of the 51 units directly observed at both the initial and final checkpoints, 9 (17.6\%) change role. These shifts motivate combining source reliability with a recent window of target responses.

\

\subsection{Effectiveness of Source-Unit Valuation}

Table~\ref{tab:data-selection-reweighting} compares DUSV with
meta-reweighting, targeted influence estimation, and scalable data valuation
methods under the same TransReID protocol. In-Run Data Shapley is not included
because its standard task-directed formulation relies on a labeled validation
utility, which is unavailable for the unlabeled target domain; replacing it
with TSE would constitute a DUSV-specific adaptation rather than a direct
comparison. Existing baselines estimate sample difficulty, training influence,
or intrinsic data geometry, but do not measure how a source-unit update affects
the evolving target structure. DUSV achieves 27.44 mAP and 51.70 Rank-1,
outperforming the strongest baseline by 0.66 and 0.99 points, respectively.
Performance also increases from image-level valuation (25.91/48.82) to
identity-level valuation (26.16/50.21) and identity-camera valuation
(27.44/51.70), indicating that the finer granularity captures
camera-conditioned transfer effects hidden by coarser groupings.

\begin{table}[t]
\centering
\scriptsize
\setlength{\abovecaptionskip}{2pt}
\setlength{\belowcaptionskip}{1pt}
\vspace{-1mm}

\begin{minipage}[t]{0.66\columnwidth}
\vspace{0pt}
\centering
\setlength{\tabcolsep}{1.25pt}
\renewcommand{\arraystretch}{0.86}

\begin{tabular}{@{}lcccccc@{}}
\toprule
\multicolumn{7}{c}{\textit{(a) Valuation design}} \\
\midrule
Variant
& SDE
& TSE
& Run
& Gate
& mAP
& R1 \\
\midrule
Baseline
& -- & -- & -- & --
& 23.98 & 46.02 \\

SDE-based
& \checkmark & -- & -- & --
& 24.96 & 47.62 \\

TSE-based
& -- & \checkmark & -- & --
& 25.41 & 48.51 \\

Dual final
& \checkmark & \checkmark & -- & --
& 26.02 & 49.21 \\

Dual in-run
& \checkmark & \checkmark & \checkmark & --
& 26.86 & 50.58 \\

Full DUSV
& \checkmark & \checkmark & \checkmark & \checkmark
& \textbf{27.44} & \textbf{51.70} \\
\bottomrule
\end{tabular}
\end{minipage}
\hfill
\begin{minipage}[t]{0.31\columnwidth}
\vspace{0pt}
\centering
\setlength{\tabcolsep}{1.8pt}
\renewcommand{\arraystretch}{1.08}

\begin{tabular}{@{}lcc@{}}
\toprule
\multicolumn{3}{c}{\textit{(b) Weight use}} \\
\midrule
Weighting
& mAP
& R1 \\
\midrule
None
& 23.98
& 46.02 \\

Source
& 26.35
& 49.63 \\

Target
& 26.61
& 50.08 \\

Source+Target
& \textbf{27.44}
& \textbf{51.70} \\
\bottomrule
\end{tabular}
\end{minipage}

\caption{
Ablation of DUSV valuation and source--target reweighting on
Market-1501$\rightarrow$MSMT17.
}
\label{tab:core-ablation}
\vspace{-2mm}
\end{table}

\begin{table}[t]
\centering
\scriptsize
\setlength{\tabcolsep}{2.4pt}
\renewcommand{\arraystretch}{0.90}
\setlength{\abovecaptionskip}{2pt}
\setlength{\belowcaptionskip}{1pt}

\vspace{-1mm}
\begin{tabular}{@{}llcc@{}}
\toprule
Observer & Variant & mAP & R1 \\
\midrule
\multirow{3}{*}{SDE}
& w/o compactness $E_{\mathrm{id}}$
& 27.02 & 50.98 \\
& w/o separation $E_{\mathrm{inter}}$
& 26.84 & 50.72 \\
& w/o cross-camera term $E_{\mathrm{xcam}}$
& 26.46 & 49.96 \\
\midrule
\multirow{4}{*}{TSE}
& w/o local conflict $E_{\mathrm{conf}}$
& 26.78 & 50.44 \\
& w/o cross-camera term $E_{\mathrm{conn}}$
& 26.41 & 49.82 \\
& w/o cluster separation $E_{\mathrm{sep}}$
& 26.67 & 50.18 \\
& w/o trajectory term $E_{\mathrm{traj}}$
& 26.89 & 50.63 \\
\midrule
Full DUSV
& All components
& \textbf{27.44} & \textbf{51.70} \\
\bottomrule
\end{tabular}
\caption{Ablation of SDE and TSE components on
Market-1501$\rightarrow$MSMT17.}
\label{tab:observer-ablation}
\vspace{-2mm}
\end{table}

\begin{figure}[!htbp]
\centering
\includegraphics[width=\linewidth]{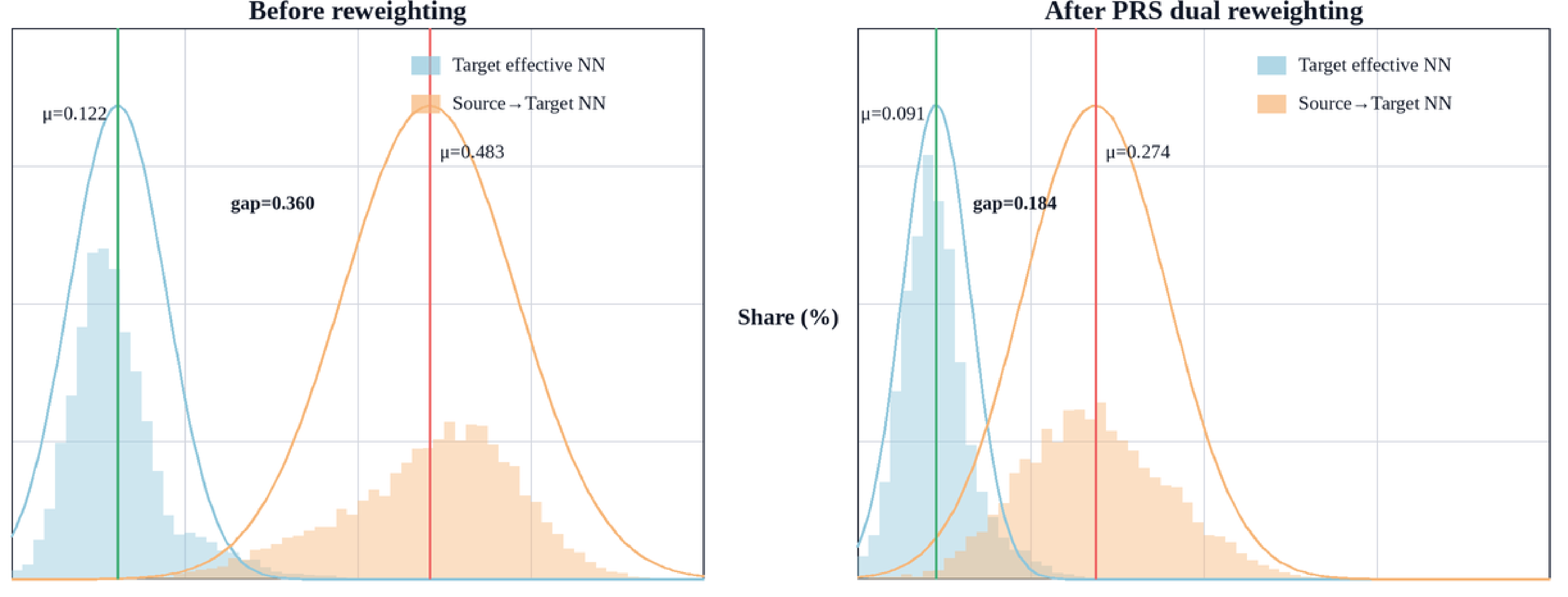}
\caption{
PRS reshapes the effective source--target distribution on
Market-1501$\rightarrow$MSMT17, reducing the domain gap.
}
\label{fig:source-target-distance}
\end{figure}

\subsection{Plug-in Evaluation across UDA ReID Methods}

Table~\ref{tab:single-source-cross-domain-ours} evaluates DUSV as a plug-in
for UDA ReID methods under matched training settings. DUSV improves CNN-,
Transformer-, and vision-language-based hosts across transfer directions,
with gains of up to 4.0 mAP and 5.7 Rank-1 points. Together with multi-source
UDA gains reported in the supplement, these results support the generality
of DUSV across architectures, adaptation objectives, and source-domain
configurations. The larger gains on MSMT17 suggest that source-side valuation
is useful under severe domain shift. Fig.~\ref{fig:source-target-distance}
further shows that PRS reduces the source--target mean gap from 0.360 to
0.184, consistent with a shift toward a more target-compatible training
distribution.

\begin{table}[t]
\centering
\scriptsize
\setlength{\tabcolsep}{3.0pt}
\renewcommand{\arraystretch}{0.90}

\vspace{-1mm}
\begin{tabular}{@{}lcccc@{}}
\toprule
Stage
& Units
& Spearman $\rho\uparrow$
& Kendall $\tau\uparrow$
& Sign Acc.$\uparrow$ \\
\midrule
Early
& 300 & 0.72 & 0.55 & 81.3\% \\

Middle
& 300 & \textbf{0.82} & \textbf{0.65}
& \textbf{87.5\%} \\

Late
& 300 & 0.77 & 0.60 & 84.4\% \\
\midrule
Mean
& -- & \textbf{0.77} & \textbf{0.60}
& \textbf{84.4\%} \\
\bottomrule
\end{tabular}
\vspace{-2mm}
\caption{
ISRE fidelity to two-epoch source-replay omission on
Market-1501$\rightarrow$MSMT17; all rank correlations satisfy
$p<0.001$.
}

\label{tab:isre-deletion-fidelity}
\end{table}

\begin{table}[!t]
\centering
\scriptsize
\setlength{\tabcolsep}{1.7pt}
\renewcommand{\arraystretch}{0.92}
\setlength{\abovecaptionskip}{2pt}
\setlength{\belowcaptionskip}{1pt}
\vspace{-1mm}
\begin{tabular}{@{}cc|cc|lc@{}}
\toprule
\multicolumn{2}{c|}{History length $L$}
& \multicolumn{2}{c|}{Threshold $T_v$}
& \multicolumn{2}{c}{PRS weights
$(w_{\mathrm{pro}},w_{\mathrm{sup}})$} \\
Value & mAP/R1
& Value & mAP/R1
& Setting & mAP/R1 \\
\midrule

$1$
& 26.86/50.57
& $0.10$
& 27.18/51.08
& $(1.0,1.0)$
& 23.98/46.02 \\

$3$
& 27.25/51.22
& $0.15$
& 27.37/51.49
& $(1.2,0.3)$
& \textbf{27.44/51.70} \\

$\mathbf{5}$
& \textbf{27.44/51.70}
& $\mathbf{0.20}$
& \textbf{27.44/51.70}
& $(1.4,0.1)$
& 25.91/49.08 \\

$7$
& 27.38/51.54
& $0.25$
& 27.29/51.35
& $(1.6,0.0)$
& 24.47/46.96 \\

\bottomrule
\end{tabular}
\caption{
Sensitivity to history length $L$, stability threshold $T_v$, and
PRS weights on Market-1501$\rightarrow$MSMT17.
}

\label{tab:hyperparameter-ablation}
\vspace{-2mm}
\end{table}

\subsection{Ablation and Sensitivity Analysis}
\label{sec:ablation}

\textbf{Core Design Ablation.}
Combining SDE and TSE yields 26.02 mAP. Accumulating recent responses raises mAP to 26.86, and stability gating raises it to 27.44 (Table~\ref{tab:core-ablation}). Joint source--target weighting outperforms either path alone. After restart on Market-1501$\rightarrow$MSMT17, the learned assignments yield 27.44 mAP and 51.70 Rank-1. Shuffling the same weights across units gives 23.88/45.90, and assigning states randomly in the same PRS proportions gives 23.71/45.61.

\textbf{Structural Observer Ablation.}
Table~\ref{tab:observer-ablation} shows that every observer term contributes.
Within SDE, $E_{\mathrm{id}}$, $E_{\mathrm{inter}}$, and
$E_{\mathrm{xcam}}$ capture compactness, separation, and cross-camera
consistency; within TSE, $E_{\mathrm{conf}}$, $E_{\mathrm{conn}}$,
$E_{\mathrm{sep}}$, and $E_{\mathrm{traj}}$ capture conflict, connectivity,
separation, and temporal stability.

\textbf{Intervention Fidelity.}
For each tested unit, we compare target structural energy after two epochs of ordinary replay and after omitting the unit from replay. Across three checkpoints, raw ISRE scores have a mean Spearman correlation of 0.77 and 84.4\% sign agreement with the omission-induced energy changes (Table~\ref{tab:isre-deletion-fidelity}).

\textbf{Temporal and PRS Sensitivity.}
Table~\ref{tab:hyperparameter-ablation} explains why temporal aggregation
and PRS are effective. Setting $L=5$ balances noisy responses against stale
history, while stability over $T_v=0.15$--$0.25$ shows that gating is
threshold-robust. Recovering the baseline without PRS confirms that valuation
acts through reweighting; degradation with aggressive weights supports the
conservative $(1.2,0.3)$ setting.

\section{Conclusion}

We have presented DUSV for target-conditioned source-data valuation in UDA person
ReID, revealing that source transferability is neither intrinsic nor static,
but evolves with the target structure. DUSV jointly models source reliability
and target structural utility over identity-camera units, estimates their
checkpoint-local effects through ISRE within a single training run, and
converts stable trajectories into PRS weights for coordinated source replay
and target pseudo-cluster optimization. Across multiple datasets and UDA ReID
hosts, DUSV outperforms existing valuation and reweighting methods and improves
performance by up to 4.0 mAP and 5.7 Rank-1 points. Intervention analyses and
ablations further validate the estimated source-unit effects and the key design
choices. These results establish dynamic, target-conditioned valuation as a
practical perspective for data optimization in cross-domain learning.

\section*{Acknowledgments}
This work was partially supported by the National Natural Science Foundation of China (No. 62472016) and the Fundamental Research Funds for the Central Universities.

\bibliography{DUSV,CJIG}


\end{document}